\documentclass[pdflatex,sn-nature]{sn-jnl}
\usepackage{graphicx,amsmath,amssymb,booktabs,array,microtype,placeins}
\hypersetup{bookmarksdepth=2,pdftitle={Large language models augment human estimates of emotion judgments of body movement but fail to replicate interpretive diversity},pdfauthor={Huakun Liu and colleagues}}
\begin{document}
\title[Modeling emotion judgments from body movement]{
Large language models augment human estimates of emotion judgments of body movement but fail to replicate interpretive diversity
}

\author[1,2]{\fnm{Huakun} \sur{Liu}}
\author[1,2]{\fnm{Xin} \sur{Wei}}
\author*[3]{\fnm{Miao} \sur{Cheng}}\email{cheng@tohoku.ac.jp}
\author[1]{\fnm{Felix} \sur{Dollack}}
\author[3]{\fnm{Victor} \sur{Schneider}}
\author[4]{\fnm{Chien-Chung} \sur{Chen}}
\author[1]{\fnm{Hideaki} \sur{Uchiyama}}
\author[1]{\fnm{Kiyoshi} \sur{Kiyokawa}}
\author*[1]{\fnm{Monica} \sur{Perusquia-Hernandez}}\email{perusquia@ieee.org}

\affil[1]{\orgdiv{Cybernetics and Reality Engineering Laboratory}, \orgname{Nara Institute of Science and Technology}, \orgaddress{\city{Nara}, \postcode{630-0192}, \country{Japan}}}
\affil[2]{\orgdiv{Graduate School of Information Sciences}, \orgname{Tohoku University}, \orgaddress{\city{Sendai}, \postcode{980-8579}, \state{Miyagi}, \country{Japan}}}
\affil[3]{\orgdiv{Research Institute of Electrical Communication}, \orgname{Tohoku University}, \orgaddress{\city{Sendai}, \postcode{980-8577}, \state{Miyagi}, \country{Japan}}}
\affil[4]{\orgdiv{Department of Psychology}, \orgname{National Taiwan University}, \orgaddress{\city{Taipei}, \postcode{10617}, \country{Taiwan}}}

\abstract{
Using the most common emotion expression label to describe a body movement can obscure disagreement among observers.
Can large language models capture this disagreement by modeling how often observers choose each emotion label?
To address this question, we collected 32,399 emotion judgment labels from 180 Japanese adults across 180 acted emotion expressions and five presentation conditions.  
One group read scenarios alone; the other groups read movement descriptions or viewed animations, with or without a scenario providing situational context.
Among human observers, situational context increased recognition of the performer's intended emotion by 4.73\%, while motion animations improved recognition by 10.74\% compared with textual descriptions of the motions used to express an emotion.
Then, we asked 12 models to model the judgment distributions of human ratings from text, with five of them also receiving animation videos.
All 12 captured variation across performances, but none matched the agreement between judgment distributions from two random halves of each observer group.
Despite this gap, combining model outputs with human judgments from only three observers improved estimates of other observers' responses.
These findings suggest that language models can supplement limited human data, but human validation remains essential for each target population and presentation condition.
}

\maketitle
\unnumbered

\section{Introduction}
Emotional expressions are conveyed through multiple channels, including facial expressions, vocal cues, and body movements.
Facial and vocal expressions have been extensively studied as sources of emotional information~\cite{Russell2003,Schirmer2017}. 
In particular, dynamical facial expressions are found to increase emotion expression recognition~\cite{krumhuberRoleFacialMovements2023b}, and accuracy in judgments of expression spontaneity~\cite{perusquia-hernandezHumanPerceptionBiosignalbased2019, perusquia-hernandezSpatiotemporalFacialMuscle2026}.
In cases of low emotional clarity, facial dynamics and body movements are recruited as cues to interpret an emotional expression signal~\cite{krumhuberRoleFacialMovements2023b, albohnSharedSignalHypothesis2022}
Indeed, facial details may be difficult to discern at a distance or when the face is obscured, while vocal cues are absent when a person remains silent and may be masked by background noise~\cite{Smith2009,Morgan2021, Ross2022}.
Therefore, body movements can provide emotional cues when other channels are limited~\cite{Ross2022,Atkinson2004, Liu2025Generative}.
Computational emotion recognition typically evaluates whether a system can identify a single target emotion assigned to an expression~\cite{Kleinsmith2013}.
However, the emotion a person, performer, or producer intends to convey may differ from what observers perceive~\cite{LeMau2021}.
Moreover, the same body movement can signal several plausible emotional interpretations across observers~\cite{Volkova2014,Liu2025LLMPerceiver,meng2011multi}.
Of the 1,700 upper-body movement sequences examined by Volkova and colleagues~\cite{Volkova2014}, 85\% had a single most frequent label, but only about 40\% elicited the same label from a majority of observers.
Therefore, characterizing human emotion perception requires examining how judgments are distributed across alternative interpretations, as well as measuring recognition of the intended emotion message.

One factor that shapes the distribution of perceptual judgments is the information available to the observer.
Body movement conveys emotion through cues such as posture, speed, and coordination~\cite{Atkinson2004,Zacharatos2014}.
Information about the same body movement can be conveyed through different presentation formats, such as visual depictions and textual descriptions.
These formats may differ in the amount and type of movement information they provide, as well as in how readily observers can interpret the available cues, potentially leading to different emotional interpretations.
In addition, observers also rely on situational context to interpret ambiguous behavior in everyday life~\cite{Barrett2011,Kret2010,Goel2024,LeMau2021}.
Even without observable expressive behavior, descriptions of situations can provide information from which emotions can be inferred~\cite{Troiano2023}.
Previous research suggests that the influence of contextual information depends on the relative clarity of emotional cues~\cite{Steward2025}.
Specifically, their meta-analysis showed that adding a congruent body posture increased observers’ agreement with the target emotion label more when the facial expression alone was less clear.
Accordingly, situational context may play a greater role in resolving ambiguity when a presentation format provides less informative movement cues.
This raises the question of how presentation formats of movement, e.g., visual versus textual, and situational context jointly shape judgments of human emotional expression.

Answering this question requires estimating the full distribution of human judgments for each movement across different information conditions.
However, collecting such data is costly and time-consuming.
A small group of observers may be enough to identify the most common interpretation of a movement, but larger samples are needed to capture less frequent yet recurring ones.
Therefore, a computational method that estimates distributions of human judgments could complement human annotation and make it feasible to study the diversity of human emotion perception across a wider range of movements and conditions.
Large language models (LLMs) are promising candidates for this role, given recent evidence that they can reason about emotions and context~\cite{Feng2024,Marjieh2024,Schlegel2025,Yeo2025,Liu2025LLMPerceiver}.

For LLMs to serve this purpose, their estimations must capture the variability in human judgments~\cite{Wu2024,sethu2019ambiguous}.
Consider two movements whose most common label is sadness: in one, observers overwhelmingly agree on sadness, whereas in the other, they are almost evenly split between sadness and guilt.
Evaluating a model solely on the most common response treats both cases identically, missing a major difference in human agreement~\cite{Uma2021}.
Therefore, assessing how closely LLMs match human perception requires comparing full judgment distributions rather than top responses alone~\cite{Liu2025LLMPerceiver,Gandhi2024}.

Even if a model matches human judgments in a single setting, it should also respond to changes in available information the way humans do.
Although prior work has used LLMs for emotion recognition and human judgment simulation~\cite{Bhattacharyya2025VLMEmotion,Marjieh2024}, evaluations built on fixed emotion labels or aggregated responses reveal little about how model--human alignment shifts across conditions.
A model may closely match human judgments in one presentation format but diverge in another, or exhibit different levels of alignment depending on whether situational context is provided.
Moreover, extra information can improve a model's ability to identify the intended emotion without bringing its judgment distribution any closer to human observers'.
Whether LLMs reproduce the effects of presentation format and situational context on human emotion perception thus remains an open question.

In this work, we address these questions through two complementary studies of emotional body-movement perception.
In Study~1, we conducted a human perception experiment to investigate the individual and combined effects of movement presentation format (animations versus textual descriptions) and situational context on recognition of the intended emotion message and the distribution of categorical emotion judgments.
In Study~2, we evaluated 12 LLMs on the same stimuli and conditions to measure how closely they reproduced the human patterns observed in Study~1.
We compared human and LLM judgments at both categorical and distributional levels and tested whether models shift their responses to changes in movement presentation format and context in the same manner humans do.
Finally, we examined whether gains in recognizing the intended emotion translated into closer alignment with human judgment distributions.

\section{Results}
\subsection{Study 1: A human benchmark for emotional body movement}
\begin{figure}[htbp]
\centering\includegraphics[width=\linewidth]{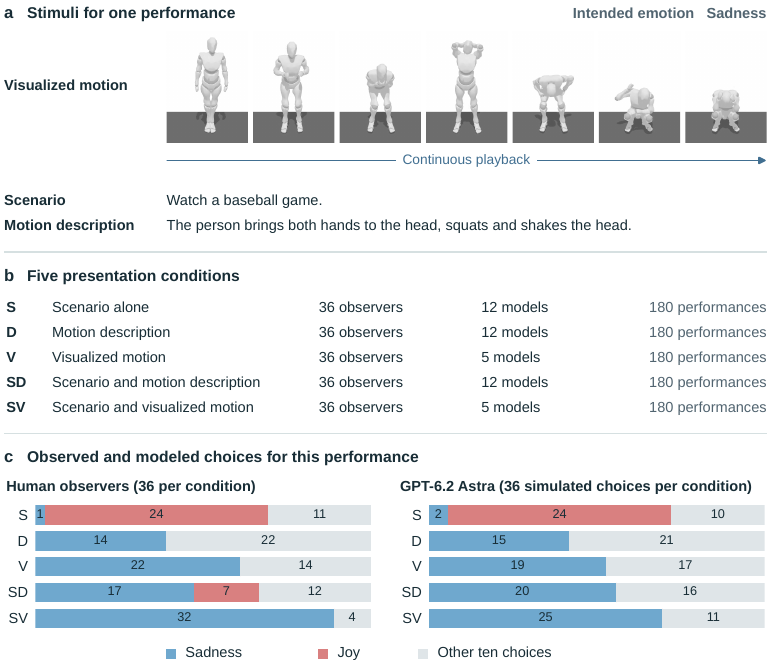}
\caption{\textbf{From a single performance to five judgment distributions.}
\textbf{a}, Example stimuli for one performance (intended emotion: sadness): visualized motion (a continuous avatar animation), a brief situational scenario, and a written motion description.
\textbf{b}, Experimental conditions. Independent groups of 36 observers judged all 180 performances under one of five conditions: scenario alone (S), motion description alone (D), visualized motion alone (V), scenario with motion description (SD), or scenario with visualized motion (SV).
All twelve models were evaluated on the text conditions (S, D, SD), and five were also evaluated on the visual conditions (V, SV).
\textbf{c}, Observed human counts compared with GPT-6.2 Astra's estimated counts.
Each row represents one presentation condition.
The left bar shows the choices of 36 human observers, and the right bar shows 36 simulated choices from a single GPT-6.2 Astra forecast.
Blue indicates sadness (the intended emotion), rose indicates joy, and gray combines the other ten emotion categories.}
\label{fig:design}
\end{figure}

In Study~1, we examined how presentation format and situational context shape observers' interpretations of the same body movements.
We selected 180 performances from the Japanese subset of DIEM-A~\cite{cheng2025diema}, with five performers each enacting three scenarios per emotion across twelve emotions.
More details on the dataset and the rationale for selecting the performers are provided in Supplementary Method~1.
For each performance, we prepared three stimuli (Fig.~\ref{fig:design}a): the brief scenario provided by the performer to aid their emotion expression, a written motion description, and visualized motion. The visualized motion is an animation of a standardized avatar reproducing the recorded movement.

We recruited 180 Japanese adults and assigned them to five independent groups of 36 (Fig.~\ref{fig:design}b and Supplementary Fig.~1).
Two groups read the motion description, either alone (D) or with the scenario (SD).
Two other groups watched the visualized motion, either alone (V) or with the scenario (SV).
The fifth group read only the scenario (S), providing a baseline for judgments based on context alone.
Because each observer judged all 180 performances in a single condition, comparisons across conditions reflect differences between independent groups.

For each emotion expression performance, observers selected one of twelve emotion labels in a forced-choice task and rated valence (1 = unpleasant, 9 = pleasant) and arousal (1 = low, 9 = high) on a continuous two-dimensional Affect Grid.
In total, we collected 32,399 categorical judgments and 32,400 valence--arousal ratings.
For each performance and condition, we then calculated the proportion of responses assigned to each emotion label (Fig.~\ref{fig:design}c shows one example).
This yielded 900 judgment distributions, with 899 based on 36 responses to match the human participant ratings sample size and one based on 35 (one categorical response in the S condition was lost due to a network issue).

\FloatBarrier

\subsection{Study 1: Movement representation and context shape emotion perception}

\begin{figure}[htbp]
\centering\includegraphics[width=\linewidth]{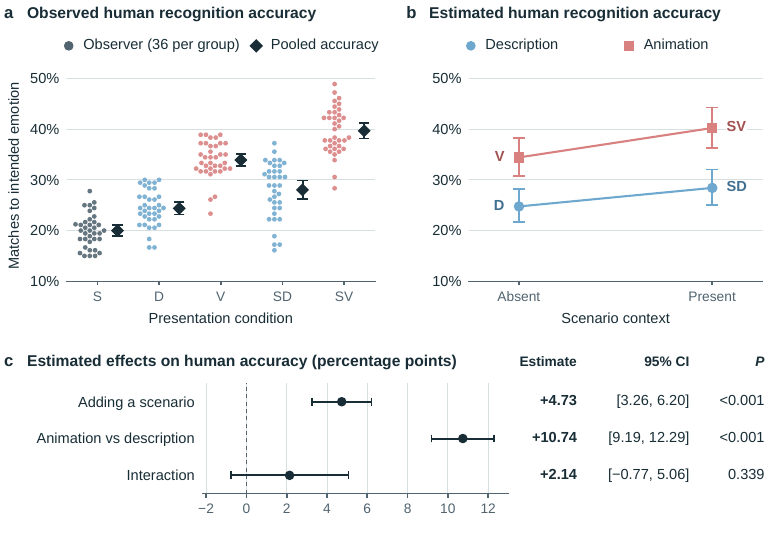}
\caption{\textbf{Human observers recognized the intended emotion more often from animations than from descriptions.
Adding a scenario improved recognition in both formats.}
Accuracy is the percentage of judgments matching the performer's intended emotion.
\textbf{a}, Observed accuracy across the five presentation conditions.
Dots show individual accuracies for 36 observers per condition, diamonds show pooled accuracy, and error bars show 95\% confidence intervals for mean observer accuracy.
S, scenario alone; D, description alone; V, animation alone; SD, scenario with description; SV, scenario with animation.
\textbf{b}, A logistic mixed-effects model fitted to 25,920 human judgments estimated recognition probabilities and 95\% CIs for descriptions (blue circles) and animations (rose squares) with and without a scenario.
\textbf{c}, Average effects on accuracy and their interaction (scenario effect for animations minus that for descriptions), in percentage points.
The dashed line marks zero.
Error bars show 95\% CIs calculated using the delta method.}
\label{fig:recognition}
\end{figure}

Human observers' recognition accuracy varied across presentation conditions, ranging from 20.0\% for scenarios alone (S) to 39.7\% for animations accompanied by a scenario (SV; Fig.~\ref{fig:recognition}a and Table~\ref{tab:human}).
To separate the effects of movement format and situational context, we fitted a mixed model to the 25,920 judgments from the four conditions that included movement information (D, V, SD, and SV; Supplementary Note~2).
Both movement format and context improved recognition of the intended emotion (Fig.~\ref{fig:recognition}b,c).
Averaged across formats, adding a scenario increased the fitted recognition probability by 4.73\% (95\% confidence interval (CI): 3.26 to 6.20; $P < 0.001$).
Averaged across context conditions, animations outperformed descriptions by 10.74\% (95\% CI: 9.19 to 12.29; $P < 0.001$).
Contrary to the expectation that context would help more when fewer movement cues were available, the estimated gain from context was 3.66\% for descriptions compared with 5.80\% for animations (Fig.~\ref{fig:recognition}c).

\begin{table}[htbp]
\caption{Human observers' recognition accuracy and observer disagreement across the five presentation conditions.}\label{tab:human}
\centering\tablebodyfont
\renewcommand{\arraystretch}{1.12}
\setlength{\tabcolsep}{3.4pt}
\begin{tabular*}{\linewidth}{@{\extracolsep{\fill}}lrrrrr@{}}
\toprule
Condition & Judgments & Observed accuracy (\%) & 95\% CI & Macro-F1 & $H$ \\
\midrule
Scenario (S) & 6,479 & 20.0 & [18.9, 21.1] & 0.170 & 0.574 \\
Description (D) & 6,480 & 24.4 & [23.2, 25.6] & 0.222 & 0.611 \\
Animation (V) & 6,480 & 33.9 & [32.7, 35.1] & 0.321 & 0.553 \\
Scenario + description (SD) & 6,480 & 28.0 & [26.2, 29.9] & 0.255 & 0.610 \\
Scenario + animation (SV) & 6,480 & 39.7 & [38.1, 41.2] & 0.374 & 0.506 \\
\bottomrule
\end{tabular*}
\par\smallskip
\begin{minipage}{\linewidth}\tablebodyfont\raggedright Observed accuracy is the percentage of recorded judgments in each condition that matched the intended emotion. The 95\% confidence interval (CI) for mean accuracy reflects variation across the 36 observers who judged the same 180 performances, computed from individual accuracies. Macro-F1 is the unweighted average of F1 scores across the twelve emotion labels, and $H$ is the mean normalized entropy across performances.\end{minipage}
\end{table}

The recognition accuracy also varied widely across emotions (Supplementary Fig.~2).
Each group of 36 observers judged 15 performances per emotion, yielding 540 judgments per emotion per condition.
Among observers who read descriptions alone (readers), gratitude was recognized in 328 of 540 judgments, whereas jealousy was recognized in only 18.
Presentation format also shaped which alternative labels competed with the intended emotion.
For performances intended to express anger, readers without a scenario chose anger in 186 of 540 judgments and joy in 100, whereas observers who watched animations alone (viewers) chose anger in 307 judgments and joy in only 28.

To assess agreement within each viewers and readers group, we calculated the normalized entropy of the label choices for each performance (Table~\ref{tab:human}).
Normalized entropy ranges from zero, when all observers choose the same label, to one, when choices are split evenly across all twelve labels.
Among readers, mean entropy was nearly identical without a scenario (0.611) and with one (0.610); among viewers, it was lower overall and decreased with a scenario (0.553 vs. 0.506).
Analyses relating observer disagreement to response times and answer revisions are reported in Supplementary Fig.~3 and Supplementary Notes~2 and 3.
To measure agreement between the two groups (readers and viewers), we compared their full twelve-label distributions for each performance using Jensen--Shannon divergence (JSD), where 0 indicates identical distributions.
Mean JSD decreased from 0.296 without a scenario to 0.219 with one (a decrease of 0.077; 95\% CI: 0.054 to 0.100).
The ranking of labels by response frequency also grew more similar: mean Spearman correlation rose from 0.387 to 0.575 (an increase of 0.189; 95\% CI: 0.145 to 0.233).
Thus, a shared scenario brought readers' and viewers' judgments closer together.

\FloatBarrier
\subsection{Study 2: LLMs model human judgment distributions for individual performances}

In the baseball example (Fig.~\ref{fig:design}c), GPT-6.2 Astra allocated 15 of 36 choices to sadness for the description alone, closely matching the 14 observed; a metric based solely on the winning label would score this estimation as a complete match.
However, among the remaining choices, the model assigned only one to disgust and five to shame, whereas readers chose disgust seven times and shame once.
To test whether LLMs can capture full human judgment distributions beyond the leading label, we evaluated 12 models in Study~2 on the same stimuli and conditions used in Study~1.
All 12 models listed in Table~\ref{tab:models} were tested on the three text conditions (S, D, and SD).
Among them, five (Gemma 4 31B, Muse-Glimmer 30B, Gemini 3.8 Flash, Gemini 4 Neon, and GPT-6.2 Astra) were also tested on visualized motion alone (V) and with a scenario (SV).
To match the number of human observers per condition in Study~1, we asked each model to allocate 36 choices across the twelve emotion labels for each performance and condition without revealing the intended emotion or human responses; each allocation constituted one forecast.
In total, we collected 8,280 forecasts (6,480 text and 1,800 visual), with the five multimodal models contributing 900 forecasts each and the seven text-only models contributing 540 each.
Throughout, we refer to comparisons in which human observers and LLMs received the same presentation condition as matched-input comparisons.

To test whether forecasts captured differences across performances rather than merely mirroring the systematic label preferences, we compared each forecast with human responses to the same performance in the text conditions (readers) and contrasted this with randomly shuffled pairings within each condition.
Shuffling preserved the overall frequency of each emotion label while breaking the link to individual performances.
We evaluated agreement using JSD for label proportions, Spearman correlation for label rankings, and modal agreement (how often models and readers agreed on the most frequent label, with fractional credit for ties).
Lower JSD and higher rank correlation and modal agreement indicate closer alignment.

Across all 12 models, correctly paired performances yielded substantially lower JSD and higher rank correlation than shuffled pairings (Table~\ref{tab:models}).
Mean JSD ranged from 0.172 to 0.332 for matched performances compared with 0.439 to 0.558 for shuffled pairings, while mean Spearman correlation ranged from 0.407 to 0.612 compared with 0.149 to 0.220.
Alignment also varied substantially across models.
Across the three text conditions (S, D, and SD), mean JSD ranged from 0.172 to 0.190 for the four hosted models compared with 0.235 to 0.332 for the eight locally run models, with Gemini 4 Neon achieving both the lowest mean JSD (0.172) and the highest mean rank correlation (0.612).

\begin{table}[htbp]
\caption{Agreement with human readers. In each matched column, the best score is bold and the second best is underlined. Hosted models appear above the divider and locally run models below.}\label{tab:models}
\centering\tablebodyfont
\renewcommand{\arraystretch}{1.12}
\setlength{\tabcolsep}{2.5pt}
\begin{tabular*}{\linewidth}{@{\extracolsep{\fill}}lrrrrrr@{}}
\toprule
 & \multicolumn{2}{c}{JSD $\downarrow$} & \multicolumn{2}{c}{Spearman $\rho$ $\uparrow$} & \multicolumn{2}{c}{Modal agreement $\uparrow$} \\
\cmidrule(lr){2-3}\cmidrule(lr){4-5}\cmidrule(lr){6-7}
Model & Matched & Shuffled & Matched & Shuffled & Matched & Shuffled \\
\midrule
GPT-5.5 & 0.189 & 0.443 & 0.575 & 0.220 & 0.556 & 0.169 \\
GPT-6.2 Astra & \underline{0.188} & 0.499 & \underline{0.599} & 0.196 & 0.571 & 0.168 \\
Gemini 3.8 Flash & 0.190 & 0.481 & 0.598 & 0.203 & \underline{0.576} & 0.171 \\
Gemini 4 Neon & \textbf{0.172} & 0.460 & \textbf{0.612} & 0.198 & \textbf{0.594} & 0.167 \\
\midrule
GPT-OSS 120B & 0.255 & 0.459 & 0.499 & 0.187 & 0.485 & 0.164 \\
GPT-OSS 20B & 0.266 & 0.466 & 0.479 & 0.186 & 0.503 & 0.188 \\
Muse-Glimmer 30B & 0.264 & 0.452 & 0.472 & 0.149 & 0.435 & 0.132 \\
GLM-4.7 Flash & 0.282 & 0.466 & 0.451 & 0.179 & 0.431 & 0.156 \\
Gemma 4 31B & 0.235 & 0.520 & 0.563 & 0.189 & 0.523 & 0.162 \\
Gemma 3 27B & 0.273 & 0.439 & 0.407 & 0.156 & 0.389 & 0.186 \\
Qwen 3.8 27B & 0.332 & 0.558 & 0.451 & 0.170 & 0.447 & 0.176 \\
Qwen 4 & 0.308 & 0.511 & 0.489 & 0.203 & 0.382 & 0.156 \\
\bottomrule
\end{tabular*}
\par\smallskip
\begin{minipage}{\linewidth}\tablebodyfont\raggedright
Matched scores compare forecasts with readers' judgments of the same performance. Shuffled scores average 20,000 permutations within each condition.
Scores weight scenario alone (S), description alone (D), and both (SD) equally (180 performances each).
Arrows indicate closer agreement. JSD denotes Jensen--Shannon divergence.
Supplementary Tables~7 and 8 report input coverage and retries.
\end{minipage}
\end{table}

\begin{figure}[htbp]
\centering\includegraphics[width=\linewidth]{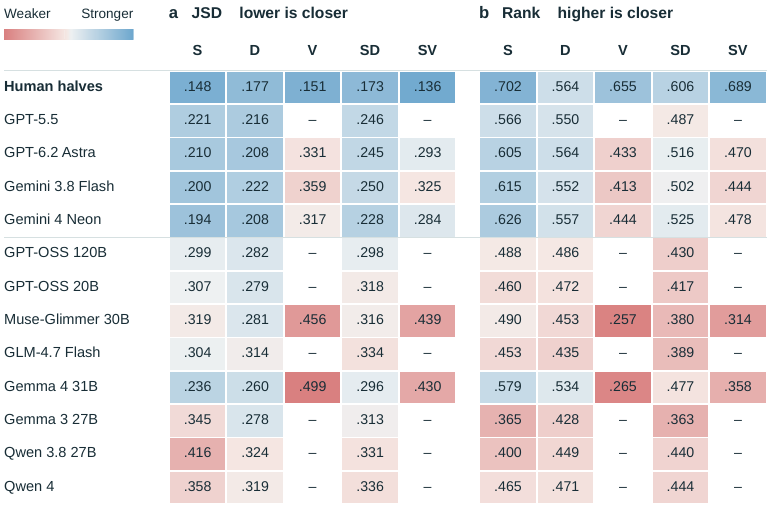}
\caption{\textbf{No model matched human agreement on the distribution of emotion judgments.}
For each of 1,000 random splits per condition, we compared one half of the observer group and each model with the same held-out half.
\textbf{a}, Mean Jensen--Shannon divergence (JSD) across the twelve emotion labels (lower is a closer alignment).
\textbf{b}, Mean Spearman rank correlation of label proportions (higher is a closer alignment).}
\label{fig:agreement}
\end{figure}

To benchmark this alignment against agreement between human observers, we repeatedly split each 36-person group in half and compared both each model and one human half against the same held-out half.
Across all 46 available model--condition combinations (12 models across S, D, and SD; 5 models across V and SV), mean JSD was lower between human halves than between any model and the held-out half (Fig.~\ref{fig:agreement}a).
For descriptions alone (D), mean JSD was 0.177 between human halves compared with 0.208--0.324 across models; for animations alone (V), this gap widened to 0.151 versus 0.317--0.499.

\FloatBarrier
\subsection{Study 2: Context and motion format shape human--LLM agreement}

\begin{figure}[htbp]
\centering\includegraphics[width=\linewidth]{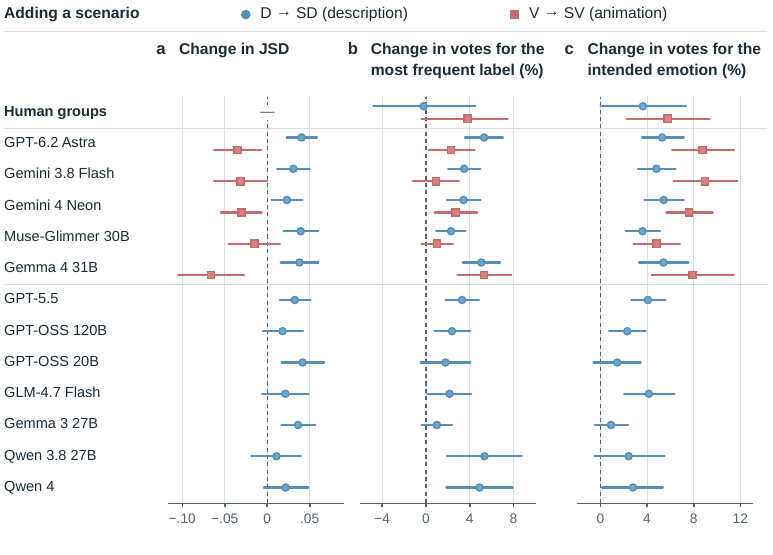}
\caption{\textbf{Adding a scenario shifts human--LLM agreement in opposite directions for descriptions and animations.}
Blue circles show the effect of adding a scenario to a motion description ($\mathrm{D}\rightarrow\mathrm{SD}$); rose squares show the effect of adding a scenario to an animation ($\mathrm{V}\rightarrow\mathrm{SV}$).
The first five models received both formats.
\textbf{a}, Change in Jensen--Shannon divergence (JSD) between each model and the corresponding human group; negative values indicate closer agreement.
\textbf{b}, Change in the percentage of votes for the most frequent label (identified separately for each human group and each model forecast).
\textbf{c}, Change in the percentage of votes for the intended emotion.
Dashed vertical lines mark zero.}
\label{fig:context}
\end{figure}

Adding a scenario had opposite effects on the degree to which the models agreed with human readers versus viewers (Fig.~\ref{fig:context}a).
We compared each forecast with the full response distribution of the human group given the same information.
For descriptions ($\mathrm{D}\rightarrow\mathrm{SD}$), adding a scenario reduced agreement with readers across all 12 models: mean JSD increased by 0.011--0.042, and Spearman rank correlation decreased by 0.016--0.080.
For animations ($\mathrm{V}\rightarrow\mathrm{SV}$), by contrast, adding a scenario improved agreement with viewers for all five multimodal models: mean JSD fell by 0.015--0.066 and rank correlation rose by 0.024--0.092.
Restricting both comparisons to the same five multimodal models confirmed this reversal: mean JSD increased by 0.034 for descriptions but decreased by 0.036 for animations, yielding an exploratory paired difference (animation minus description) of $-0.070$ (95\% CI: $-0.094$ to $-0.046$).

To understand this reversal, we examined how strongly observers and models concentrated their votes on a single emotion (Fig.~\ref{fig:context}b,c).
For each performance, we measured the percentage of votes assigned to the most frequent label (identified separately for each human group and model) and the percentage assigned to the intended emotion.
Adding a scenario barely changed the mean percentage of votes for the most frequent label among readers (46.0\% to 45.8\%) but raised it by 3.78\% among viewers.
However, every model concentrated more votes on its most frequent label in every available format, by 1.0\% to 5.3\% for descriptions and 0.9\% to 5.3\% for animations, while also assigning more votes to the intended emotion.
Thus, adding context increased the concentration of human judgments for animations but had little effect for descriptions, whereas LLM forecasts became more concentrated in both formats.

We next examined how movement format shaped human--LLM agreement.
For each performance, we scored the description forecast against readers and the animation forecast against viewers.
All five multimodal models showed higher JSD for animations than for descriptions in both contexts.
Without a scenario ($\mathrm{D}\rightarrow\mathrm{V}$), mean JSD across the five models rose from 0.200 to 0.364, an increase of 0.164 (95\% CI: 0.140 to 0.188).
With a scenario ($\mathrm{SD}\rightarrow\mathrm{SV}$), it rose from 0.234 to 0.328, an increase of 0.094 (95\% CI: 0.069 to 0.119).

\begin{figure}[htbp]
\centering\includegraphics[width=\linewidth]{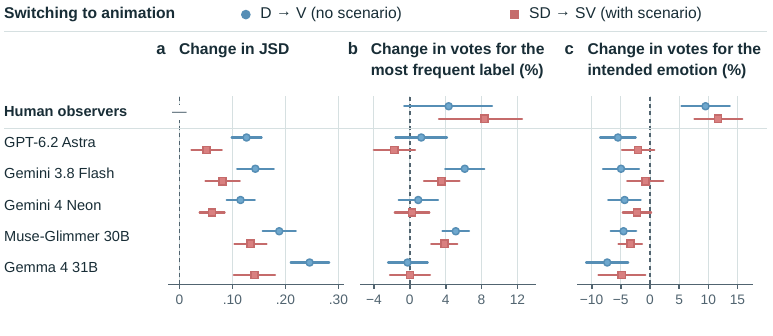}
\caption{\textbf{Viewers chose the intended emotion more often than readers did, yet all five models estimate the opposite.}
Blue circles show changes without a scenario ($\mathrm{D}\rightarrow\mathrm{V}$) and rose squares show changes with a scenario ($\mathrm{SD}\rightarrow\mathrm{SV}$), computed as animation minus description.
\textbf{a}, Change in Jensen--Shannon divergence (JSD) against the corresponding human group (readers or viewers); positive values indicate weaker agreement. The dash marks the human reference row.
\textbf{b}, Change in the percentage of votes for the most frequent label (identified separately for each human group and each model forecast).
\textbf{c}, Change in the percentage of votes for the intended emotion.
Points show means across 180 performances, and error bars show pointwise 95\% bootstrap confidence intervals across performances (also resampling observers within each group of 36 for human estimates in \textbf{b,c}). Dashed vertical lines mark zero.}
\label{fig:visual}
\end{figure}

Switching to animations also produced clear differences in vote concentration and intended-emotion recognition (Fig.~\ref{fig:visual}b,c).
Among human observers, viewers concentrated more votes on their most frequent label than readers did, by 4.34\% without a scenario (95\% CI: $-0.63$ to 9.17) and 8.33\% with one (95\% CI: 3.26 to 12.52; Fig.~\ref{fig:visual}b).
Across models, the corresponding shifts ranged from $-0.25$\% to $+6.13$\% without a scenario and from $-1.73$\% to $+3.86$\% with one.
For the intended emotion, observers and models moved in opposite directions in both contexts (Fig.~\ref{fig:visual}c).
Viewers assigned more votes to the intended emotion than readers did, by 9.52\% without a scenario and 11.65\% with one.
In contrast, all five models estimated decreases, ranging from 4.35\% to 7.33\% without a scenario and 0.80\% to 4.85\% with one.

\FloatBarrier
\subsection{Study 2: Visual input has opposite effects on intended-label accuracy}

\begin{table}[htbp]
\caption{Modal accuracy against the performer's intended emotion. In each condition, the highest score is bold and the second highest is underlined, including ties.}\label{tab:intended}
\centering\tablebodyfont
\renewcommand{\arraystretch}{1.12}
\setlength{\tabcolsep}{3.4pt}
\begin{tabular*}{\linewidth}{@{\extracolsep{\fill}}lrrrrrr@{}}
\toprule
 & \multicolumn{5}{c}{Modal accuracy (\%)} & \multicolumn{1}{c}{} \\
\cmidrule(lr){2-6}
Source & S & D & V & SD & SV & Ties \\
\midrule
GPT-5.5 & 21.7 & 33.9 & --- & 39.2 & --- & 19 \\
GPT-6.2 Astra & 21.6 & \textbf{35.6} & 22.5 & 39.2 & 36.1 & 16 \\
Gemini 3.8 Flash & \underline{24.7} & 34.7 & \underline{25.0} & \underline{40.3} & \underline{40.3} & 16 \\
Gemini 4 Neon & 22.5 & \underline{35.2} & \underline{25.0} & \textbf{43.6} & 37.8 & 29 \\
\midrule
GPT-OSS 120B & 19.5 & 33.6 & --- & 33.8 & --- & 34 \\
GPT-OSS 20B & 18.5 & 31.7 & --- & 33.2 & --- & 25 \\
Muse-Glimmer 30B & 22.9 & 34.5 & 15.6 & 39.2 & 25.6 & 96 \\
GLM-4.7 Flash & 21.1 & 29.4 & --- & 35.8 & --- & 53 \\
Gemma 4 31B & 23.1 & 33.6 & 21.9 & 36.1 & 31.4 & 43 \\
Gemma 3 27B & 13.6 & 27.8 & --- & 26.7 & --- & 34 \\
Qwen 3.8 27B & 16.7 & 29.7 & --- & 29.4 & --- & 9 \\
Qwen 4 & 13.2 & 27.2 & --- & 27.8 & --- & 14 \\
\midrule
Humans & \textbf{26.1} & 33.2 & \textbf{42.8} & 39.7 & \textbf{52.3} & 37 \\
\bottomrule
\end{tabular*}
\par\smallskip
\begin{minipage}{\linewidth}\tablebodyfont\raggedright
Lines separate hosted models, locally run models, and human groups (36 observers each). Table~\ref{tab:human} reports individual accuracy.
Scores average 180 performances, with $1/k$ credit if the intended emotion is among the $k$ labels with the highest count and 0 otherwise.
S denotes scenario, D description, V animation, SD scenario with description, and SV scenario with animation.
Ties count cases with multiple top labels across conditions. Dashes indicate unavailable inputs.
\end{minipage}
\end{table}

\begin{figure}[htbp]
\centering\includegraphics[width=\linewidth]{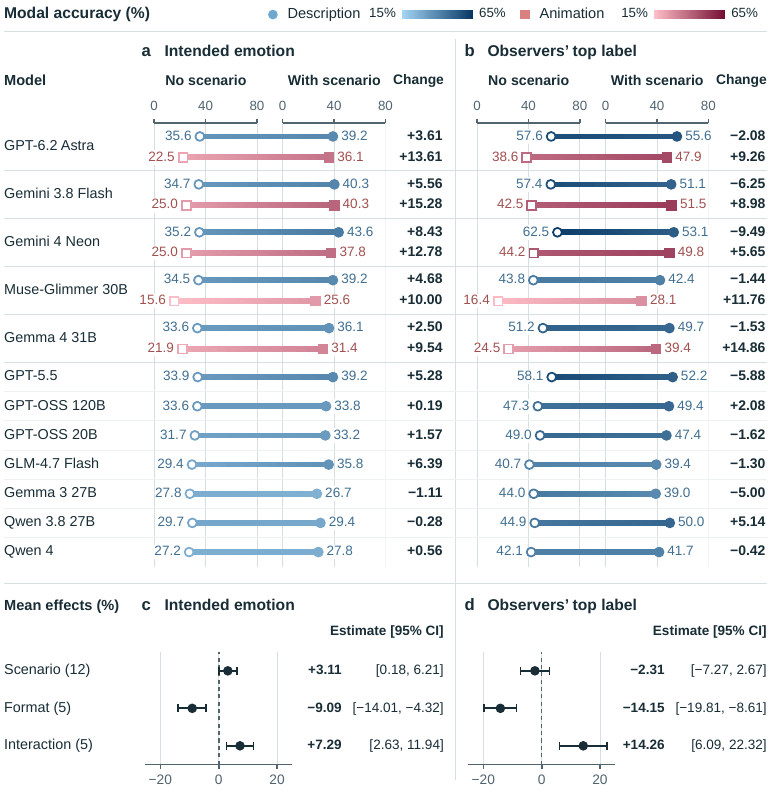}
\caption{\textbf{The same model forecasts scored against two reference labels. With added context, 9 of 12 models matched the intended emotion more often and readers' top choice less often.
For animations, adding a scenario improved both scores for all five models.}
\textbf{a}, Modal accuracy against the performer's intended emotion.
\textbf{b}, Agreement with the most frequent human choice in each condition (observers' top label).
Each row pairs scores across 180 performances without a scenario (open marker) and with one (filled marker); blue circles denote descriptions and rose squares denote animations. Both axes span 0--80\%, darker shades indicate higher scores on a common 15--65\% scale, and changes are shown in percentage points using unrounded scores.
\textbf{c,d}, Mean effects in percentage points for the intended emotion (\textbf{c}) and observers' top label (\textbf{d}). The scenario effect uses descriptions across all 12 models; for the five multimodal models, the format effect compares animations with descriptions averaged over context conditions, and the interaction subtracts the scenario gain for descriptions from that for animations, weighting each eligible model equally.}
\label{fig:modal_accuracy}
\end{figure}

An emotion can receive more votes without becoming the most frequent choice.
We therefore asked whether the shifts in votes for the intended emotion (Fig.~\ref{fig:context}c and Fig.~\ref{fig:visual}c) also changed how often that emotion ranked first, a measure we call modal accuracy (Table~\ref{tab:intended}).
Unlike the individual-level accuracy in Table~\ref{tab:human}, modal accuracy evaluates the most frequent label in each model forecast or human group against the performer's intended emotion.

Switching from descriptions to animations affected modal accuracy in opposite directions for human groups and multimodal models (Fig.~\ref{fig:modal_accuracy}a,c).
Among human groups, the intended emotion ranked first more often for viewers than for readers, by 9.58\% without a scenario and 12.59\% with one.
In contrast, across the five multimodal models, mean modal accuracy decreased by 12.73\% without a scenario and 5.44\% with one.
Adding a scenario to descriptions, by contrast, improved modal accuracy for both readers and models on average (Fig.~\ref{fig:modal_accuracy}a,c).
Readers' modal accuracy rose from 33.19\% to 39.72\%, and 10 of 12 models improved, raising mean model accuracy from 32.24\% to 35.35\% ($+3.11$\%; 95\% CI: 0.18\% to 6.21\%).
Adding a scenario to animations produced larger gains.
Viewers' modal accuracy rose from 42.78\% to 52.31\%, and all five multimodal models improved, from a mean of 21.98\% to 34.22\% ($+12.24$\%; 95\% CI: 8.13\% to 16.41\%).
Across these same five models, the scenario gain was 4.95\% for descriptions compared with 12.24\% for animations, yielding a context-by-format interaction of 7.29\% (95\% CI: 2.63 to 11.94; Fig.~\ref{fig:modal_accuracy}c).

\subsection{Study 2: LLMs can recognize intended emotion signals better but agree less with humans}

To test whether gains in recognizing the intended emotion also brought models closer to human consensus, we scored the same forecasts against the most frequent human choice in each performance and condition (Fig.~\ref{fig:modal_accuracy}b,d).
Whereas the intended emotion was fixed for a given performance, the most frequent human choice could vary across presentation conditions.

For descriptions, adding a scenario lowered agreement with readers' most frequent choice for 10 of 12 models (Fig.~\ref{fig:modal_accuracy}b).
Notably, 9 of the 12 models became more accurate at identifying the intended emotion while matching readers less often.
Mean agreement with readers fell from 49.89\% to 47.58\% ($-2.31$\%; 95\% CI: $-7.27$ to 2.67; Fig.~\ref{fig:modal_accuracy}d).
For animations, by contrast, adding a scenario improved both intended-emotion accuracy and agreement with viewers for all five multimodal models (Fig.~\ref{fig:modal_accuracy}b).
Mean agreement with viewers rose from 33.24\% to 43.34\% ($+10.10$\%; 95\% CI: 4.79 to 15.48).
For these same five models, mean agreement with readers on descriptions fell by 4.16\%, making the scenario gain 14.26\% larger for animations than for descriptions (95\% CI: 6.09 to 22.32; Fig.~\ref{fig:modal_accuracy}d).
Finally, switching from descriptions to animations reduced agreement with observers' most frequent choice.
The five multimodal models matched viewers' top choices 14.15\% less often than they matched readers' top choices (95\% CI: 8.61 to 19.81; Fig.~\ref{fig:modal_accuracy}d).
Model accuracy was therefore lower for animations under both scoring rules, even though human groups identified the intended emotion more accurately from animations than from descriptions.

\FloatBarrier
\subsection{Cross-study: LLMs improve estimates from small groups of observers}

A group of three observers can select at most three of the twelve emotion labels for a given performance, leaving the remaining nine labels with zero votes even if other observers commonly choose them.
We therefore asked whether combining judgments from a small group of observers with an LLM forecast could yield better estimates of how outside observers distribute their choices across all twelve labels.

For each of the four movement conditions (D, SD, V, and SV), we held out 18 observers for evaluation and drew smaller groups from the remaining 18 observers.
We repeated this split across 1,000 random partitions, keeping the same observers in each group across all 180 performances within each partition.
Each estimate was scored against the individual choices of the 18 held-out observers using the multiclass Brier score, which measures squared probability error across the twelve labels (lower values indicate better estimates).

For each performance and condition, we calculated the distribution of emotion labels selected by a group of three observers.
We then averaged this distribution with the distribution of 36 simulated choices estimated by each model for the same performance and condition, giving equal weight to the two distributions.
This procedure was applied separately to each model.
Across all 34 matched model--condition combinations (12 models in D and SD; 5 models in V and SV), this combined estimate achieved a lower mean Brier score than either the group's observed label frequencies or the model alone, with a median reduction of 0.1344 relative to the observed frequencies (Supplementary Table~20).
However, part of this gain could arise simply from assigning small probabilities to labels that the three human raters happened to miss.
To isolate the added value of a performance-specific forecast, we constructed a frequency-smoothing baseline that replaced the model forecast with the same group's overall label frequencies across the other 179 performances.
This baseline gave the group's judgments of the current performance the exact same weight as in the model-assisted estimate.

\begin{figure}[!t]
\centering\includegraphics[width=\linewidth]{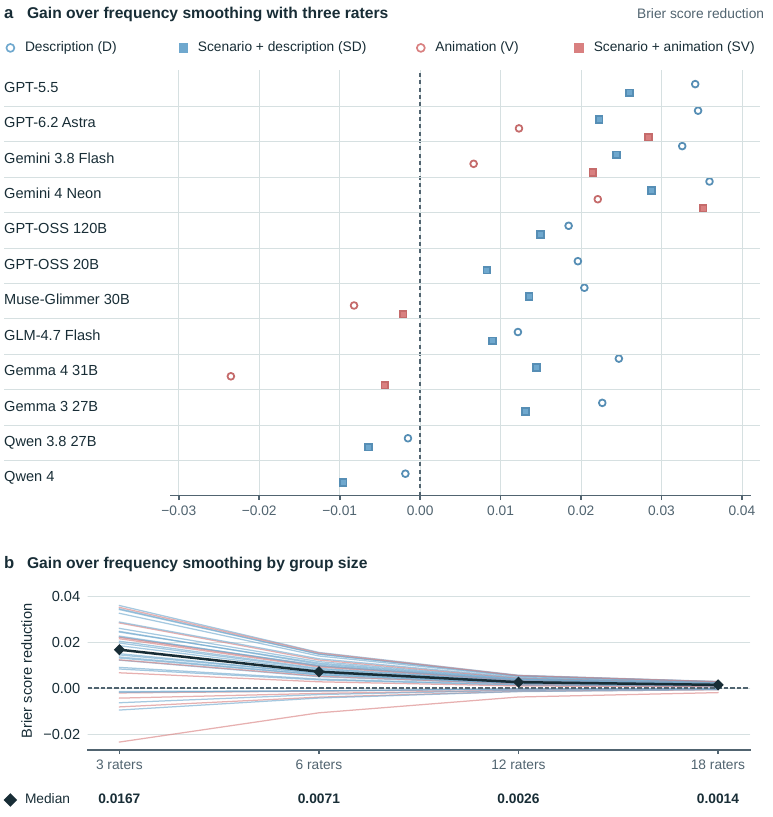}
\caption{\textbf{Combining model forecasts with judgments from small groups of observers to estimate others' choices.
With three raters, model forecasts outperformed frequency smoothing in 26 of 34 comparisons.}
Gain is the reduction in mean multiclass Brier score relative to frequency smoothing, with positive values favoring model assistance. Dashed lines mark zero.
\textbf{a}, Gains for groups of three observers across the 34 matched model--condition combinations. Each point averages over 180 performances and 1,000 random observer partitions, with 18 observers held out for evaluation. Blue denotes descriptions and rose denotes animations; open circles indicate no scenario and filled squares indicate a scenario.
\textbf{b}, Gains across group sizes, where each thin line traces one of the 34 model--condition combinations and dark diamonds (with values below the axis) mark the median gain. In both panels, the model forecast and the smoothing distribution each carry the weight of three raters.}
\label{fig:assistance}
\end{figure}

Model assistance outperformed frequency smoothing in 26 of 34 comparisons, with a median Brier score reduction of 0.0167 (Fig.~\ref{fig:assistance}a).
For descriptions, 10 of 12 models improved on smoothing both with and without a scenario, with Qwen 3.8 27B and Qwen 4 as the only exceptions.
For animations, 3 of 5 models improved on smoothing in both contexts, with Muse-Glimmer 30B and Gemma 4 31B as the exceptions.
Pointwise 95\% bootstrap intervals across performances favored model assistance in 25 comparisons and smoothing in two (both in V), while the remaining seven intervals included zero.

To illustrate the scale of these gains, groups of three readers in the description-only condition (D) achieved a mean Brier score of 0.9218.
Frequency smoothing reduced this score to 0.8043, and combining each group's judgments with forecasts from Gemini 4 Neon lowered it further to 0.7683, an additional gain of 0.0360 (95\% bootstrap CI: 0.0301 to 0.0422).
Because observers may assign different emotions to the same performance, even a perfect estimate of the underlying human judgment distribution generally yields a nonzero expected Brier score.
We estimated this minimum expected score as 0.6912 from the mean pairwise disagreement among the 36 readers across the 180 performances in the description-only condition.
Thus, assistance from Gemini 4 Neon reduced the estimated error remaining above this minimum by 31.8\% relative to frequency smoothing.
By contrast, pairing judgments from the same groups with forecasts from Qwen 4 yielded a score of 0.8061, slightly worse than smoothing.

As group size increased, the median advantage over frequency smoothing shrank to 0.0071 for 6 human raters, 0.0026 for 12 human raters, and 0.0014 for 18 human raters, although the number of comparisons favoring assistance remained at 26 of 34 at every group size (Fig.~\ref{fig:assistance}b).
Because the model forecast kept a fixed weight equivalent to three raters, its share of the combined estimate declined from one half in a group of 3 observers to one seventh in a group of 18 observers.
On their own, model forecasts outperformed the group's observed label frequencies in 26 comparisons with 3 raters, 8 with 6 raters, and none with 12 or 18 raters.

Finally, the benefit depended on the weight placed on the model forecast and extended across movement formats.
With three human raters, assigning the added distribution the weight of one rater in both methods lowered the median gain over smoothing to 0.0053, whereas assigning it the weight of six human raters raised the median gain to 0.0277.
In a cross-format test mimicking a practical workflow in which written descriptions already exist, we paired three viewers' judgments of an animation with description-based forecasts under the same scenario condition.
Assistance improved on smoothing in 20 of 24 such comparisons, with a median gain of 0.0142.
Supplementary Note~7 and Supplementary Data~4 report full results across weights, scoring rules, and partitions.

\FloatBarrier
\section{Discussion}
Observers can perceive different emotions in the same body movement~\cite{Volkova2014}.
We investigated how the extent of this disagreement varied with movement presentation format and situational context.
In Study~1, observers who viewed animations agreed more closely with one another and recognized the intended emotion more often than those who read movement descriptions.
Adding a scenario improved recognition in both formats, but disagreement decreased among viewers and changed little among readers (Fig.~\ref{fig:recognition}a,b and Table~\ref{tab:human}).
Across 32,399 human judgments and 8,280 model forecasts, we find that current LLMs capture genuine structure in how people distribute their emotion judgments, yet fail to reproduce how human perception responds to changes in available information.
In every condition, all tested models fell short of agreement between independent halves of human observers.
Models also diverged further from readers when situational context was added to descriptions, and multimodal models shifted in the opposite direction from human observers when switching from descriptions to animations.
At the same time, pairing model forecasts with judgments from small groups of observers improved distributional estimates over statistical frequency smoothing.
Together, these findings show that current LLMs can complement sparse human annotations, but cannot yet replace human observers when evaluating how presentation format and context shape perceived emotion.

Study~1 clarifies how movement cues and situational context jointly organize human judgments.
Animations yielded higher recognition of the intended emotion than motion descriptions (by 10.74\%) and lower observer disagreement, underscoring that dynamic spatiotemporal cues such as speed, timing, and postural coordination carry affective information that verbal summaries lose~\cite{Atkinson2004,Zacharatos2014,deGelder2015}.
Adding a scenario improved recognition across both formats and pulled readers' and viewers' judgment distributions closer together, reducing mean Jensen--Shannon divergence (JSD) from 0.296 to 0.219 and raising Spearman rank correlation from 0.387 to 0.575.
Steward et al.~\cite{Steward2025} found that congruent visual cues helped most when the target expression was relatively unclear.
We found no reliable evidence of a larger benefit from written scenarios for descriptions than for animations (3.66\% versus 5.80\%, interaction $P=0.339$, Supplementary Note~2).
Moreover, adding a scenario was beneficial to lower disagreement among viewers (entropy 0.553 to 0.506) while leaving disagreement among readers unchanged (0.611 to 0.610).
A likely explanation is that descriptions remain compatible with multiple emotional interpretations even after context is introduced: the scenario shifts which emotions readers consider plausible without collapsing their uncertainty.
In animations, by contrast, kinematic cues and situational assessments appear to reinforce one another, allowing viewers to converge on a narrower set of interpretations~\cite{Barrett2011,Kret2010,Volkova2014}.
These results show why measuring only top-label accuracy or only overall disagreement is insufficient, because a group can redistribute its votes across competing emotions while remaining equally divided overall.

Study~2 demonstrates that evaluating full judgment distributions exposes a fundamental distinction between recognizing a performer's intent and matching human observers.
A model generating a distribution makes two consequential choices: how much weight to place on the leading emotion and how to divide the remaining weight among competing alternatives.
In the baseball performance example (Fig.~\ref{fig:design}), GPT-6.2 Astra nearly matched readers on the leading label (sadness) yet reversed their secondary choices between disgust and shame.
A researcher selecting stimuli for a study of sadness might accept that forecast, whereas a researcher studying confusions between sadness and disgust would be misled.
More importantly, intent recognition and perceptual alignment can move in opposite directions.
When a scenario was added to motion descriptions, 10 of 12 models became better at identifying the intended emotion, and 9 of 12 improved on intended-emotion accuracy while matching readers' most frequent choice less often.
Simultaneously, all 12 models diverged further from readers' full response distributions.
Consistent with broader work on human label variation and probability calibration~\cite{Plank2022,Baan2024,Inoshita2026EmotionUncertainty}, these findings show that higher accuracy against a ground-truth label does not guarantee closer correspondence with human perceptual distributions.

Examining vote concentration helps explain why adding a scenario had opposite effects on model agreement across formats, weakening alignment with readers ($\mathrm{D}\rightarrow\mathrm{SD}$) for all 12 models while improving alignment with viewers ($\mathrm{V}\rightarrow\mathrm{SV}$) for all five multimodal models.
Across both formats, adding context caused every model to sharpen its forecast, concentrating more votes on its most frequent label and on the intended emotion.
Among viewers, context similarly increased consensus on the leading label (by 3.78\%), so model sharpening moved in the same direction as human perception and partially compensated for weak visual grounding.
However, among readers, context left concentration on the leading label essentially flat (46.0\% to 45.8\%). Therefore, model over-sharpening pulled forecasts away from readers' flatter distributions.
Liu et al.~\cite{Liu2025LLMPerceiver} found that adding scenarios to motion descriptions improved agreement between model forecasts and the judgments of people who watched the movements.
When we compared forecasts with the judgments of people who read the same descriptions as the models, adding scenarios reduced agreement for all 12 models.

The sharpest divergence between humans and models emerged when switching from motion descriptions to animations.
Whereas human observers assigned substantially more votes to the intended emotion for animations than for descriptions (by 9.52\% without a scenario and 11.65\% with one), all five multimodal models estimated decreases (4.35\% to 7.33\% without a scenario and 0.80\% to 4.85\% with one), accompanied by large increases in distributional divergence and drops in modal accuracy under both scoring rules.
This reversal likely reflects an asymmetry between semantic pre-encoding and kinematic perception.
Human-curated descriptions distill movement into emotionally salient actions, such as holding one’s head or crouching.
These linguistic cues align closely with the affective and appraisal priors that LLMs acquire through text training~\cite{Marjieh2024,ThejllMadsen2026AppraisalTheory}.
Standardized avatar animations strip away facial expressions, scene backgrounds, and verbal scaffolding, forcing models to infer emotion directly from body kinematics.
While human viewers decode timing, speed, and coordination effortlessly from continuous motion, current vision-language models appear far less sensitive to pure bodily dynamics~\cite{Bhattacharyya2025VLMEmotion,Piterman2026BodilyVocalEmotion}.
Technical differences also co-vary with format in our study. Human viewers watched continuous playback, whereas visual model inputs were sampled from continuous videos, and models were instructed to forecast observer distributions rather than infer performer intent directly.
However, the impact of visual input varied substantially across architectures, even among models receiving identical frame sequences.
Disentangling text selection effects from temporal under-sampling would require testing multiple independent human descriptions per movement alongside varied frame rates and prompting strategies within the same model.

These format differences have direct consequences for how affective computing benchmarks and training datasets are constructed.
Meng et al.~\cite{meng2011multi} proposed predicting multiple emotion scores for each body posture.
When we used agreement between independent groups of observers as a benchmark, no model achieved the level of distributional agreement observed between independent halves of human observers across all 46 model--condition pairs.
Thereby confirming that model forecasts still leave a substantial gap relative to human reproducibility.
Furthermore, readers and viewers differed markedly in how they interpreted identical performances.
For example, readers frequently labeled anger performances as joy, whereas viewers rarely did.
These differences suggest that annotations based on written descriptions may not transfer reliably to visual applications, or vice versa.
Using text-derived annotations to train or evaluate visual emotion systems risks baking systematic perceptual biases into a dataset before a model sees its first example.
Preserving soft-label distributions rather than collapsing judgments to single ground-truth labels~\cite{Fornaciari2021,Plank2022}, and validating those distributions in the exact presentation format of the target task, is therefore essential.

Despite falling short of human-level agreement on their own, LLMs offer an advantage when human annotation resources are tightly constrained.
With only three raters per performance, an empirical histogram leaves at least nine of twelve emotion categories empty, creating severe sampling error.
Crucially, much of this error can be reduced without any model simply by smoothing with the group's own overall label frequencies from other performances.
Testing against this frequency-smoothing baseline showed that LLM assistance still added value in 26 of 34 matched comparisons, and even improved animation estimates when description-based forecasts were paired with three human viewers (20 of 24 comparisons).
However, this benefit depends on two conditions.
First, model quality is important: weaker systems such as Qwen 3.8 27B and Qwen 4 on descriptions, or Muse-Glimmer 30B and Gemma 4 31B on animations, performed worse than simple smoothing.
Second, the gain is concentrated in small groups of observers and drops as group size grows from 3 to 18, and no model alone outperformed a group of 12 observers.
Rather than replacing human annotation, LLMs are best suited to hybrid workflows~\cite{Niu2025}, such as supplementing judgments from small groups of observers in pilot studies, screening movement libraries for expressive virtual agents~\cite{Zacharatos2014}, or prioritizing ambiguous performances for targeted follow-up annotation before final human validation.

Several aspects of the study design limit the generalizability of our findings.
The 180 performances drawn from DIEM-A~\cite{cheng2025diema} represent enacted, high-intensity expressions from five selected performers; subtler, spontaneous movements in naturalistic settings may elicit greater perceptual ambiguity and different patterns of cue weighting~\cite{Wei2025Temporal}.
All observers were Japanese adults recruited through a single online platform using personality quotas, and each judged all 180 performances under one condition.
Fatigue, learning, or recurring scenarios may therefore have influenced responses, and group-level distributions from this sample do not generalize to specific individuals or other cultural groups~\cite{Santurkar2023,Hu2024}.
Moreover, whereas observers read Japanese text, models were evaluated in English to maintain consistent instruction-following across diverse architectures.
Translation nuances and misaligned cultural priors may therefore have contributed to human--model divergence~\cite{Hu2024,Kobayashi2026EmotionalEvaluations}.
Our evaluation protocol leaves several sources of model uncertainty unquantified.
We retained valid forecasts for each model--input pair, with some models requiring multiple retries to satisfy the response constraints.
Consequently, our confidence intervals capture sampling variation across performances and observers conditional on those retained forecasts, rather than variability from prompt phrasing, stochastic decoding, or updates across model versions.
In addition, because hosted and locally run models differed simultaneously in parameter scale, training data, and serving configuration, the observed performance gap between them cannot be causally attributed to deployment method.

Taken together, our findings show that LLMs can improve estimates of human emotional judgment distributions based on responses from small groups of observers, particularly when working from text.
At the same time, the opposing responses of humans and multimodal models to animation show why human validation remains essential in studies of emotional body movement.
A researcher relying solely on current multimodal models to determine whether animating a body movement makes the intended emotion easier to recognize would reach the opposite conclusion from the human data.
Using model-generated distributions reliably therefore requires specifying the target observer group, evaluating the full distribution rather than the most frequent label alone, and verifying alignment under the exact presentation conditions of interest.

\section{Methods}

\subsection{Participants and ethics}

We recruited 180 Japanese-speaking adults through CrowdWorks in Japan (71 women, 109 men, ages 18--77 years, mean 42.9, SD 9.8).
Eligibility required Japanese proficiency and access to a desktop or laptop computer.
Participants provided informed consent before beginning the online study and received 1,100 Japanese yen upon completion.
Data collection was approved by the Institutional Review Board of the Nara Institute of Science and Technology with approval number 2023-I-38.
Each observer was assigned to a single presentation condition using an online quota-balancing procedure based on the Japanese version of the Ten-Item Personality Inventory (TIPI-J)~\cite{Oshio2012}.
The procedure prioritized unfilled trait quotas, then smaller groups, and resolved remaining ties at random.
All 180 observers were included in the analyses, with 36 in each condition.
Supplementary Methods~2 and Supplementary Data~1 document the allocation procedure and the quotas achieved.

\subsection{Emotion expression performances and presentation conditions}

Stimuli were drawn from the Japanese subset of the Diverse Intercultural E-Motion Database of Asian Performers (DIEM-A)~\cite{cheng2025diema}.
In a preliminary evaluation, six observers (5 female, 1 male, aged 22-26) judged 3,312 point-light recordings from 92 performers (
49 Japanese, 43 Taiwanese) across four emotions (anger, fear, joy, and sadness; Supplementary Methods~1).
We ranked the 49 Japanese performers from highest to lowest by mean recognition accuracy across the four emotions.
To cover a broad range of recognition difficulty, we selected five performers at approximately equal intervals in this ranking (1st, 12th, 23rd, 36th, and 48th).
Their preliminary recognition rates ranged from 39.6\% to 84.0\%.
We considered the combined duration of the recordings to keep the planned session length within one hour.
For each selected performer, we used only three high-intensity performances for each of twelve emotions: anger, contempt, disgust, fear, gratitude, guilt, jealousy, joy, pride, sadness, shame, and surprise ($5 \times 12 \times 3 = 180$ performances).
We defined the category assigned for each enactment as the intended emotion.
For each performance, we edited the performer's scenario to remove explicit emotion labels and reduce cues about the outcome. For example, references to a team winning or losing were removed from the baseball scenario.
Annotators wrote descriptions of the recorded body movements, which were then reviewed for accuracy and to remove explicit affective wording.
To produce the animations, recorded movements were retargeted onto a standardized robotic avatar to minimize appearance variation and preserve kinematic cues.

Five between-participant presentation conditions were used: four crossed movement formats (description or animation) with situational context (absent or present; D, V, SD, and SV), and a fifth presented the scenario alone (S).
We administered the experiment in Japanese using JATOS~\cite{Lange2015}.
After completing the TIPI-J for condition assignment, participants completed the State Empathy Scale~\cite{Shen2010}, the Japanese version of the Perth Alexithymia Questionnaire~\cite{Preece2018,Kashimura2025}, and a baseline affect rating (Supplementary Methods~3).
Participants then completed four practice trials followed by all 180 performances in an independently randomized order, with optional breaks between trials.
In the animation conditions (V and SV), the avatar was shown from a fixed viewpoint with its initial posture displayed for 600~ms before playing once without replay, after which the final posture remained visible.
On each trial, participants judged their first impression without knowledge of the intended emotion by completing two randomly ordered tasks: selecting one of the twelve randomly ordered emotion labels and rating valence and arousal on a continuous two-dimensional Affect Grid spanning 1 to 9~\cite{Russell1989}.

\subsection{Human judgments and recognition accuracy}

We computed the empirical label distribution $\mathbf{q}$ separately for each performance and condition.
For each performance and condition, we divided the observed counts by the number of available judgments to obtain the twelve label proportions $\mathbf{q}$.
We measured disagreement with normalized entropy, $H(\mathbf{q})=-\sum_k q_k\log(q_k)/\log(12)$.
Supplementary Notes~2 and 3 describe the analyses of individual differences and response behavior.
Observed recognition accuracy was the percentage of available judgments matching the intended emotion.
We calculated 95\% confidence intervals for the mean of the 36 individual accuracies in each condition using the $t$ distribution with 35 degrees of freedom.
Macro-F1 was the unweighted mean of the twelve category-specific F1 scores.

To evaluate the effects of situational context and movement format on trial-level recognition, we fitted a logistic mixed-effects model to the 25,920 judgments in D, SD, V and SV.
The outcome was whether an observer selected the intended emotion.
The model included crossed random intercepts for observer and performance.
We coded scenario absence and presence as $-0.5$ and $+0.5$, respectively, and description and animation as $-0.5$ and $+0.5$.
Fixed effects included both factors and their interaction.
Two-sided Wald tests assessed coefficients on the log-odds scale.
We obtained marginal recognition probabilities by integrating over the fitted distributions of the random intercepts.
For each condition, we calculated a 95\% interval for the linear predictor and transformed its endpoints to marginal probabilities using the same integration.
For differences between marginal probabilities, we used the delta method to calculate pointwise 95\% confidence intervals.
The interaction on the probability scale was the scenario gain for animations minus the gain for descriptions (Supplementary Note~2).

To compare readers with viewers, we measured the base-2 Jensen--Shannon divergence (JSD)~\cite{Lin1991} and Spearman rank correlation between their twelve label proportions for each performance.
We compared D with V and SD with SV, then averaged the reduction in JSD and the increase in correlation across performances.
For pointwise 95\% confidence intervals, we drew 20,000 bootstrap samples of the 180 performances, keeping the four conditions together for each performance.

\subsection{Model inputs and forecasts}

All twelve models received S, D and SD for each performance.
Five also received V and SV.
GPT-6.2 Astra, Muse-Glimmer 30B and Gemma 4 31B received the same ordered frames sampled from recordings at four frames per second.
Gemini 3.8 Flash and Gemini 4 Neon received videos with the same requested sampling rate.
Each prompt asked the model to model how 36 Japanese observers would distribute their first impressions across the twelve labels.
The prompt supplied an item identifier, the information for that condition, and a fixed order for reporting the labels. It asked models to consider alternative interpretations and Japanese cultural norms.
It withheld both the intended emotion and the observed responses.
The model returned twelve nonnegative integer counts summing to 36 and a brief interpretation.
We divided the counts by 36 to obtain one forecast $\mathbf{p}$ per model, performance and condition.
The 36 simulated choices formed a single observation for analysis.
For local models, we used the first saved repetition at the default temperature.
We checked identifiers, label order, and count totals, retaining one accepted response per input.
A successful retry replaced an invalid response.
For 26 Gemma 3 forecasts, we tallied 36 choices returned together in a single response.
The primary analysis included 6,480 text forecasts and 1,800 visual forecasts.
Supplementary Methods~4, Supplementary Tables~7 and 8, and Supplementary Data~2 document the prompts, model versions, settings, retries, and validation.
Separate GPT-5.5 analyses using 100 simulated choices appear in Supplementary Notes~4 and 5.

\subsection{Agreement between models and observers}

We compared each forecast with the responses to the same performance in the corresponding condition.
JSD measures the difference between the two distributions.
Spearman correlation measures agreement in the ranking of the twelve labels.
We assigned average ranks to ties and omitted undefined correlations for uniform distributions.
To test whether the models captured differences in performance, we shuffled the pairing between forecasts and human distributions independently within S, D, and SD.
We also tested whether forecasts from descriptions matched readers more closely than viewers, separately with and without a scenario, and whether adding a scenario improved agreement with readers.
For these paired comparisons, we randomly reversed the signs of performance-level differences.

We used 20,000 randomizations per test and added one to the exceedance count and the number of draws~\cite{Phipson2010}.
We applied Holm's correction~\cite{Holm1979} jointly to 96 one-sided tests covering twelve models, four comparisons and two measures.
Support for a directional hypothesis required adjusted $P<0.05$ for both measures in the predicted direction.
Supplementary Note~4 specifies these hypotheses.
An observed change in the opposite direction is descriptive under this testing procedure.

For the human comparison, we randomly divided each group of 36 into two halves 1,000 times, keeping membership fixed across performances within each split.
We scored both a model forecast and one human half against the same held-out half, exchanged the roles of the halves, and averaged over both orientations and all splits.
In S, one half contained 17 valid judgments for the performance with a missing label.
Supplementary Note~5 describes sensitivity analyses and comparisons that held the viewer group fixed while varying model input.

\subsection{Changes in agreement and modal accuracy}

In exploratory analyses, we compared the full human group and the corresponding forecast in each condition.
For any distribution, we recorded the proportion assigned to its most frequent label and the proportion assigned to the intended emotion.
We scored the most frequent label in each forecast against two references: the performer's intended emotion and the most frequent human choice for that performance and condition.
For a tie among $r$ leading labels, intended-emotion accuracy was $1/r$ if the intended label was among them and zero otherwise.
For agreement with observers, if the forecast and human group had $r$ and $s$ leading labels, respectively, the score was the number of shared leading labels divided by $rs$.
We applied the same intended-emotion scoring rule to the human group responses.
We averaged performance scores over all 180 items in each condition.

We calculated changes within each performance before averaging.
For Figs.~4 and 5, the scenario contrasts were SD minus D and SV minus V.
The format contrasts were V minus D and SV minus SD.
For JSD, a positive change indicates poorer agreement.
For Fig.~6, the mean scenario effect used SD minus D for all twelve models.
For the five multimodal models, we averaged the two format contrasts and calculated the interaction as the scenario gain for animations minus the gain for descriptions.

We obtained pointwise 95\% percentile intervals from 20,000 paired bootstrap samples of performances, keeping models, forecasts and observed groups fixed.
For intervals on changes in human vote proportions, we also resampled observers independently within each condition, keeping their responses together across performances.
Supplementary Notes~5 and 6 describe these tests, the adjustments for multiple comparisons and the exploratory analyses of disagreement (Supplementary Fig.~7, Supplementary Tables~16--19 and Supplementary Data~3).

\subsection{Prediction with small groups of observers}

In an exploratory analysis, we randomly ordered the 36 observers in each movement condition 1,000 times.
Within each ordering, the first 3, 6, 12, or 18 observers formed nested groups, and the last 18 provided the evaluation responses for all performances.
For each performance and condition, the vector $\mathbf{c}$ recorded how many of the $n$ observers in the group chose each of the twelve emotion labels.
We obtained the model's simulated label proportions $\mathbf{p}$ by dividing its twelve simulated counts by 36.
The model-assisted estimate was $(\mathbf{c}+3\mathbf{p})/(n+3)$, giving the forecast the weight of three observers.
For frequency smoothing, we replaced $\mathbf{p}$ with the same group's pooled label frequencies on the other 179 performances.
We also evaluated the group's observed label frequencies alone ($\mathbf{c}/n$) and the model alone ($\mathbf{p}$).
We computed the multiclass Brier score~\cite{Brier1950} against each held-out choice and averaged over observers, performances, and partitions.
We subtracted the assisted score from the comparator score, so a positive gain indicates better predictions with model assistance.
We summarized gains across the 34 model--condition combinations and obtained pointwise 95\% intervals from 20,000 paired bootstrap samples of performances after averaging over partitions.
Supplementary Note~7, Supplementary Table~20 and Supplementary Data~4 describe alternative weights, additional scoring rules and the use of description forecasts to supplement judgments from groups of viewers.

\subsection{Preregistration and deviations}

We preregistered Study~1 (\url{https://osf.io/2wycn/}) and Study~2 (\url{https://osf.io/grsye/}) separately on the Open Science Framework.
In Study~1, the final sample included 36 observers per condition, one more than the planned maximum of 35.
Retaining all 36 preserved the available judgments and allowed us to split each group into two sets of 18 for comparison with the models.
Because LLMs evolve rapidly, we extended the planned text-based analyses in Study~2 to twelve models to test whether the findings generalized across model families.
To match each human group size, we requested 36 choices per forecast instead of 100.
We retained the planned total of 100 for the GPT-5.5 sensitivity and personality analyses.
We treated direct comparisons between models, tests using animations as model inputs, and analyses combining forecasts with judgments from small groups of observers as exploratory.

\section*{Data Availability}
Pseudonymized data from all 180 participants are available on the Open Science Framework (\url{https://osf.io/bf75k/}).
The archive contains trial-level emotion judgments, valence and arousal ratings, response times, click counts, and questionnaire scores.
Aggregate results, human response distributions, and model forecasts are available on GitHub (\url{https://github.com/kk9six/llm-body-emotion-judgments}).
The repository includes neutralized scenarios and movement descriptions in English and Japanese.
DIEM-A provides access to the original motion expression recordings (\url{https://www.cr-ict.riec.tohoku.ac.jp/diem-a/}).

\section*{Code Availability}
The Python scripts for the statistical analyses and figures are available on GitHub (\url{https://github.com/kk9six/llm-body-emotion-judgments}), together with the prompt templates and software requirements.

\section*{Supplementary Materials}
The supplementary materials are available in the GitHub repository (\url{https://github.com/kk9six/llm-body-emotion-judgments}).

\FloatBarrier
\bibliography{sn-bibliography}

@article{Piterman2026BodilyVocalEmotion,
  author  = {Piterman, David and Dery, Hadar and Bar, Kfir
             and Meinlschmidt, Gunther and Geller, Alon
             and Shoval, Dorit Hadar and Elyoseph, Zohar
             and Refoua, Elad},
  title   = {Generative {AI} emotion recognition from
             bodily gestures and vocal tone reveals
             modality-specific performance and positivity bias},
  journal = {Sci. Rep.},
  year    = {2026},
  volume  = {16},
  number  = {1},
  pages   = {27663},
  doi     = {10.1038/s41598-026-58013-z}
}

@inproceedings{Liu2025LLMPerceiver,
  address = {Canberra, Australia},
  author    = {Liu, Huakun and Cheng, Miao and Wei, Xin
               and Dollack, Felix and Schneider, Victor
               and Uchiyama, Hideaki and Kitamura, Yoshifumi
               and Kiyokawa, Kiyoshi
               and Perusqu{\'i}a-Hern{\'a}ndez, Monica},
  title     = {Large language models as perceivers of dynamic full-body expressions of emotion},
  booktitle = {Companion Proceedings of the 27th
               International Conference on Multimodal Interaction},
  year      = {2025},
  pages     = {7--11},
  publisher = {Association for Computing Machinery},
  doi       = {10.1145/3747327.3763032}
}

@article{ThejllMadsen2026AppraisalTheory,
  author  = {Thejll-Madsen, Tobias
             and Yongsatianchot, Nutchanon
             and Marsella, Stacy},
  title   = {A Systematic Evaluation Framework on Emotion
             Inference for Large Language Models Using
             Appraisal Theory},
  journal = {IEEE Trans. Affect. Comput.},
  year    = {2026},
  volume  = {17},
  number  = {3},
  pages   = {3626--3639},
  doi     = {10.1109/TAFFC.2026.3702035}
}

@article{Kobayashi2026EmotionalEvaluations,
  author  = {Kobayashi, Maiko and Goto, Akira
             and Himuro, Akihito},
  title   = {Comparing human and {AI} emotional evaluations
             of images: {GPT-4o} performance across standard,
             persona, and language-specific prompting strategies},
  journal = {BMC Psychol.},
  year    = {2026},
  volume  = {14},
  pages   = {1325},
  doi     = {10.1186/s40359-026-05067-3}
}

@misc{Inoshita2026EmotionUncertainty,
  author        = {Inoshita, Keito and Zhou, Xiaokang
                   and Kawai, Akira and Yada, Katsutoshi},
  title = {{LLMs} capture emotion labels, not emotion uncertainty: distributional analysis and calibration of human-{LLM} judgment gaps},
  howpublished = {Preprint at \url{https://doi.org/10.48550/arXiv.2604.27345}},
  year = {2026},
  doi = {10.48550/arXiv.2604.27345}
}

@inproceedings{Bhattacharyya2025VLMEmotion,
  author    = {Bhattacharyya, Sree and Wang, James Z.},
  title     = {Evaluating vision-language models for emotion recognition},
  editor    = {Chiruzzo, Luis and Ritter, Alan
               and Wang, Lu},
  booktitle = {Findings of the Association for
               Computational Linguistics: NAACL 2025},
  year      = {2025},
  month     = apr,
  address   = {Albuquerque, New Mexico},
  publisher = {Association for Computational Linguistics},
  pages     = {1798--1820},
  doi       = {10.18653/v1/2025.findings-naacl.97},
}

@inproceedings{cheng2025diema,
  address = {Canberra, Australia},
  title = {{Asian} emotional body movement database: {Diverse Intercultural} {E-Motion} {Database} of {Asian} {Performers} ({DIEM-A})},
  author = {Cheng, Miao and Tseng, Chia-Huei and Fujiwara, Ken and Schneider, Victor and Kitamura, Yoshifumi},
  booktitle = {2025 13th International Conference on Affective Computing and Intelligent Interaction (ACII)},
  publisher = {IEEE},
  year = {2025},
  pages = {1--9},
  doi = {10.1109/ACII67994.2025.11772167}
}

@article{Atkinson2004,
  author = {Atkinson, A. P. and Dittrich, W. H. and Gemmell, A. J. and Young, A. W.},
  title = {Emotion perception from dynamic and static body expressions in point-light and full-light displays},
  journal = {Perception},
  year = {2004},
  volume = {33},
  pages = {717--746},
  doi = {10.1068/p5096}
}

@article{Barrett2011,
  author = {Barrett, L. F. and Mesquita, B. and Gendron, M.},
  title = {Context in emotion perception},
  journal = {Curr. Dir. Psychol. Sci.},
  year = {2011},
  volume = {20},
  pages = {286--290},
  doi = {10.1177/0963721411422522}
}

@article{Kret2010,
  author = {Kret, M. E. and de Gelder, B.},
  title = {Social context influences recognition of bodily expressions},
  journal = {Exp. Brain Res.},
  year = {2010},
  volume = {203},
  pages = {169--180},
  doi = {10.1007/s00221-010-2220-8}
}

@article{Volkova2014,
  author = {Volkova, E. P. and Mohler, B. J. and Dodds, T. J. and Tesch, J. and B{\"u}lthoff, H. H.},
  title = {Emotion categorization of body expressions in narrative scenarios},
  journal = {Front. Psychol.},
  year = {2014},
  volume = {5},
  pages = {623},
  doi = {10.3389/fpsyg.2014.00623}
}

@article{Marjieh2024,
  author = {Marjieh, R. and Sucholutsky, I. and van Rijn, P. and Jacoby, N. and Griffiths, T. L.},
  title = {Large language models predict human sensory judgments across six modalities},
  journal = {Sci. Rep.},
  year = {2024},
  volume = {14},
  pages = {21445},
  doi = {10.1038/s41598-024-72071-1}
}

@inproceedings{Wu2024,
  address = {Bangkok, Thailand},
  author = {Wu, W. and Li, B. and Zhang, C. and Chiu, C.-C. and Li, Q. and Bai, J. and Sainath, T. and Woodland, P.},
  title = {Handling ambiguity in emotion: From out-of-domain detection to distribution estimation},
  booktitle = {Proceedings of the 62nd Annual Meeting of the Association for Computational Linguistics (Volume 1: Long Papers)},
  year = {2024},
  pages = {2078--2093},
  doi = {10.18653/v1/2024.acl-long.114},
  publisher = {Association for Computational Linguistics}
}

@article{Lange2015,
  author = {Lange, K. and K{\"u}hn, S. and Filevich, E.},
  title = {{``Just Another Tool for Online Studies'' (JATOS)}: An easy solution for setup and management of web servers supporting online studies},
  journal = {PLOS ONE},
  year = {2015},
  volume = {10},
  pages = {e0130834},
  doi = {10.1371/journal.pone.0130834}
}

@article{Oshio2012,
  author = {Oshio, A. and Abe, S. and Cutrone, P.},
  title = {Development, reliability, and validity of the {Japanese} version of {Ten Item Personality Inventory} ({TIPI-J})},
  journal = {Jpn. J. Pers.},
  year = {2012},
  volume = {21},
  pages = {40--52},
  doi = {10.2132/personality.21.40}
}

@article{Shen2010,
  author = {Shen, L.},
  title = {On a scale of state empathy during message processing},
  journal = {West. J. Commun.},
  year = {2010},
  volume = {74},
  pages = {504--524},
  doi = {10.1080/10570314.2010.512278}
}

@article{Preece2018,
  author = {Preece, D. and Becerra, R. and Robinson, K. and Dandy, J. and Allan, A.},
  title = {The psychometric assessment of alexithymia: Development and validation of the {Perth Alexithymia Questionnaire}},
  journal = {Pers. Individ. Dif.},
  year = {2018},
  volume = {132},
  pages = {32--44},
  doi = {10.1016/j.paid.2018.05.011}
}

@article{Kashimura2025,
  author = {Kashimura, M. and Ishizu, K. and Preece, D. A.},
  title = {Assessing alexithymia in {Japanese} adults: Psychometric properties of the {Japanese} version of the {Perth Alexithymia Questionnaire}},
  journal = {Jpn. Psychol. Res.},
  year = {2025},
  doi = {10.1111/jpr.12593}
}

@article{Russell1989,
  author = {Russell, J. A. and Weiss, A. and Mendelsohn, G. A.},
  title = {Affect {Grid}: A single-item scale of pleasure and arousal},
  journal = {J. Pers. Soc. Psychol.},
  year = {1989},
  volume = {57},
  pages = {493--502},
  doi = {10.1037/0022-3514.57.3.493}
}

@article{Lin1991,
  author = {Lin, J.},
  title = {Divergence measures based on the {Shannon} entropy},
  journal = {IEEE Trans. Inf. Theory},
  year = {1991},
  volume = {37},
  pages = {145--151},
  doi = {10.1109/18.61115}
}

@article{Phipson2010,
  author = {Phipson, B. and Smyth, G. K.},
  title = {Permutation P-values should never be zero: Calculating exact P-values when permutations are randomly drawn},
  journal = {Stat. Appl. Genet. Mol. Biol.},
  year = {2010},
  volume = {9},
  pages = {39},
  doi = {10.2202/1544-6115.1585}
}

@article{Holm1979,
  author = {Holm, S.},
  title = {A simple sequentially rejective multiple test procedure},
  journal = {Scand. J. Stat.},
  year = {1979},
  volume = {6},
  pages = {65--70},
  url = {https://www.jstor.org/stable/4615733}
}

@article{Zacharatos2014,
  author = {Zacharatos, Haris and Gatzoulis, Christos and Chrysanthou, Yiorgos L.},
  title = {Automatic emotion recognition based on body movement analysis: A survey},
  journal = {IEEE Comput. Graph. Appl.},
  volume = {34}, number = {6}, year = {2014}, pages = {35--45},
  doi = {10.1109/MCG.2014.106}
}

@inproceedings{Feng2024,
  address = {Kyoto, Japan},
  author = {Feng, Shutong and Sun, Guangzhi and Lubis, Nurul and Wu, Wen and Zhang, Chao and Ga{\v{s}}i{\'c}, Milica},
  title = {Affect recognition in conversations using large language models},
  booktitle = {Proceedings of the 25th Annual Meeting of the Special Interest Group on Discourse and Dialogue},
  publisher = {Association for Computational Linguistics}, year = {2024}, pages = {259--273},
  doi = {10.18653/v1/2024.sigdial-1.23}
}

@inproceedings{Hu2024,
  address = {Bangkok, Thailand},
  author = {Hu, Tiancheng and Collier, Nigel},
  title = {Quantifying the persona effect in {LLM} simulations},
  booktitle = {Proceedings of the 62nd Annual Meeting of the Association for Computational Linguistics (Volume 1: Long Papers)},
  publisher = {Association for Computational Linguistics}, year = {2024}, pages = {10289--10307},
  doi = {10.18653/v1/2024.acl-long.554}
}

@article{Niu2025,
 author={Niu, Minxue and El-Tawil, Yara and Romana, Amrit and Mower Provost, Emily},
 title={Rethinking emotion annotations in the era of large language models},
 journal={IEEE Trans. Affect. Comput.},
 volume={16}, pages={2668--2679}, year={2025}, doi={10.1109/TAFFC.2025.3584775}
}

@article{Brier1950,
 author={Brier, Glenn W.}, title={Verification of forecasts expressed in terms of probability},
 journal={Mon. Weather Rev.}, volume={78}, pages={1--3}, year={1950}
}

@article{deGelder2015,
  author={de Gelder, B. and de Borst, A. W. and Watson, R.},
  title={The perception of emotion in body expressions},
  journal={WIREs Cogn. Sci.}, volume={6}, pages={149--158}, year={2015}, doi={10.1002/wcs.1335}
}

@inproceedings{Plank2022,
  author={Plank, Barbara},
  title={The ``problem'' of human label variation: on ground truth in data, modeling and evaluation},
  booktitle={Proceedings of the 2022 Conference on Empirical Methods in Natural Language Processing},
  pages={10671--10682}, year={2022}, publisher={Association for Computational Linguistics},
  address={Abu Dhabi, United Arab Emirates}, doi={10.18653/v1/2022.emnlp-main.731}
}

@inproceedings{Baan2024,
  author={Baan, Joris and Fern{\'a}ndez, Raquel and Plank, Barbara and Aziz, Wilker},
  title={Interpreting predictive probabilities: model confidence or human label variation?},
  booktitle={Proceedings of the 18th Conference of the European Chapter of the Association for Computational Linguistics (Volume 2: Short Papers)},
  pages={268--277}, year={2024}, publisher={Association for Computational Linguistics},
  address={St. Julian's, Malta}, doi={10.18653/v1/2024.eacl-short.24}
}

@inproceedings{Fornaciari2021,
  author={Fornaciari, Tommaso and Uma, Alexandra and Paun, Silviu and Plank, Barbara and Hovy, Dirk and Poesio, Massimo},
  title={Beyond black \& white: leveraging annotator disagreement via soft-label multi-task learning},
  booktitle={Proceedings of the 2021 Conference of the North American Chapter of the Association for Computational Linguistics: Human Language Technologies},
  pages={2591--2597}, year={2021}, publisher={Association for Computational Linguistics},
  address={Online}, doi={10.18653/v1/2021.naacl-main.204}
}

@inproceedings{Santurkar2023,
  author={Santurkar, Shibani and Durmus, Esin and Ladhak, Faisal and Lee, Cinoo and Liang, Percy and Hashimoto, Tatsunori},
  title={Whose opinions do language models reflect?},
  booktitle={Proceedings of the 40th International Conference on Machine Learning},
  pages={29971--30004}, volume={202}, year={2023}, publisher={PMLR},
  url={https://proceedings.mlr.press/v202/santurkar23a.html}
}

@article{Russell2003,
  title   = {Facial and Vocal Expressions of Emotion},
  author  = {Russell, James A. and Bachorowski, Jo-Anne
             and Fern{\'a}ndez-Dols, Jos{\'e}-Miguel},
  journal = {Annual Review of Psychology},
  volume  = {54},
  pages   = {329--349},
  year    = {2003},
  doi     = {10.1146/annurev.psych.54.101601.145102}
}

@article{Schirmer2017,
  title   = {Emotion Perception from Face, Voice, and Touch:
             Comparisons and Convergence},
  author  = {Schirmer, Annett and Adolphs, Ralph},
  journal = {Trends in Cognitive Sciences},
  volume  = {21},
  number  = {3},
  pages   = {216--228},
  year    = {2017},
  doi     = {10.1016/j.tics.2017.01.001}
}

@article{Smith2009,
  title   = {Smile Through Your Fear and Sadness:
             Transmitting and Identifying Facial Expression
             Signals Over a Range of Viewing Distances},
  author  = {Smith, Fraser W. and Schyns, Philippe G.},
  journal = {Psychological Science},
  volume  = {20},
  number  = {10},
  pages   = {1202--1208},
  year    = {2009},
  doi     = {10.1111/j.1467-9280.2009.02427.x}
}

@article{Morgan2021,
  title   = {Comparing Emotion Recognition and Word
             Recognition in Background Noise},
  author  = {Morgan, Shae D.},
  journal = {Journal of Speech, Language, and Hearing Research},
  volume  = {64},
  number  = {5},
  pages   = {1758--1772},
  year    = {2021},
  doi     = {10.1044/2021_JSLHR-20-00153}
}

@article{Ross2022,
  title   = {Are Face Masks a Problem for Emotion Recognition?
             Not When the Whole Body Is Visible},
  author  = {Ross, Paddy and George, Emily},
  journal = {Frontiers in Neuroscience},
  volume  = {16},
  pages   = {915927},
  year    = {2022},
  doi     = {10.3389/fnins.2022.915927}
}

@article{Goel2024,
  title   = {Face and context integration in emotion
             inference is limited and variable across
             categories and individuals},
  author  = {Goel, Srishti and Jara-Ettinger, Julian
             and Ong, Desmond C. and Gendron, Maria},
  journal = {Nature Communications},
  volume  = {15},
  pages   = {2443},
  year    = {2024},
  doi     = {10.1038/s41467-024-46670-5}
}

@article{Steward2025,
  title   = {Interactions between faces and visual context
             in emotion perception: A meta-analysis},
  author  = {Steward, Ben A. and Mewton, Paige
             and Palermo, Romina and Dawel, Amy},
  journal = {Psychonomic Bulletin \& Review},
  volume  = {32},
  pages   = {1987--2003},
  year    = {2025},
  doi     = {10.3758/s13423-025-02678-6}
}

@article{LeMau2021,
  title   = {Professional actors demonstrate variability,
             not stereotypical expressions, when portraying
             emotional states in photographs},
  author  = {Le Mau, Tuan and Hoemann, Katie and Lyons, Sam H.
             and Fugate, Jennifer M. B. and Brown, Emery N.
             and Gendron, Maria and Barrett, Lisa Feldman},
  journal = {Nature Communications},
  volume  = {12},
  pages   = {5037},
  year    = {2021},
  doi     = {10.1038/s41467-021-25352-6}
}

@article{Troiano2023,
  title   = {Dimensional Modeling of Emotions in Text
             with Appraisal Theories: Corpus Creation,
             Annotation Reliability, and Prediction},
  author  = {Troiano, Enrica and Oberl{\"a}nder, Laura
             and Klinger, Roman},
  journal = {Computational Linguistics},
  volume  = {49},
  number  = {1},
  pages   = {1--72},
  year    = {2023},
  doi     = {10.1162/coli_a_00461}
}

@article{Schlegel2025,
  title   = {Large language models are proficient in
             solving and creating emotional intelligence tests},
  author  = {Schlegel, Katja and Sommer, Nils R.
             and Mortillaro, Marcello},
  journal = {Communications Psychology},
  volume  = {3},
  pages   = {80},
  year    = {2025},
  doi     = {10.1038/s44271-025-00258-x}
}

@article{Gandhi2024,
  title   = {Human-like Affective Cognition in Foundation Models},
  author  = {Gandhi, Kanishk and Lynch, Zoe
             and Fr{\"a}nken, Jan-Philipp and Patterson, Kayla
             and Wambu, Sharon and Gerstenberg, Tobias
             and Ong, Desmond C. and Goodman, Noah D.},
  journal = {arXiv preprint arXiv:2409.11733},
  year    = {2024},
  doi     = {10.48550/arXiv.2409.11733}
}

@inproceedings{Yeo2025,
  title     = {Beyond Context to Cognitive Appraisal:
               Emotion Reasoning as a Theory of Mind
               Benchmark for Large Language Models},
  author    = {Yeo, Gerard Christopher and Jaidka, Kokil},
  booktitle = {Findings of the Association for
               Computational Linguistics: ACL 2025},
  pages     = {26517--26525},
  year      = {2025},
  publisher = {Association for Computational Linguistics},
  doi       = {10.18653/v1/2025.findings-acl.1359}
}

@article{Kleinsmith2013,
  title   = {Affective Body Expression Perception and Recognition: A Survey},
  author  = {Kleinsmith, Andrea and Bianchi-Berthouze, Nadia},
  journal = {IEEE Transactions on Affective Computing},
  volume  = {4},
  number  = {1},
  pages   = {15--33},
  year    = {2013},
  doi     = {10.1109/T-AFFC.2012.16}
}

@article{Uma2021,
  title   = {Learning from Disagreement: A Survey},
  author  = {Uma, Alexandra and Fornaciari, Tommaso and Hovy, Dirk
             and Paun, Silviu and Plank, Barbara and Poesio, Massimo},
  journal = {Journal of Artificial Intelligence Research},
  volume  = {72},
  pages   = {1385--1470},
  year    = {2021},
  doi     = {10.1613/JAIR.1.12752}
}

@inproceedings{Liu2025Generative,
  title={Generative learning as a tool to improve perception of emotional body motion expressions},
  author={Liu, Huakun and Cheng, Miao and Wei, Xin and Dollack, Felix and Schneider, Victor and Uchiyama, Hideaki and Tseng, Chia-Huei and Kitamura, Yoshifumi and Perusquia-Hernandez, Monica},
  booktitle={2025 13th International Conference on Affective Computing and Intelligent Interaction (ACII)},
  pages={1--9},
  year={2025},
  organization={IEEE}
}

@inproceedings{Wei2025Temporal,
	title = {Temporal Posed and Spontaneous Gesture Recognition from Electromyography in the Rock-Paper-Scissors Game},
	issn = {2156-8111},
	pages = {1--8},
	booktitle = {2025 13th International Conference on Affective Computing and Intelligent Interaction ({ACII})},
	author = {Wei, Xin and Liu, Huakun and Dollack, Felix and Perusquía-Hernández, Monica},
	date = {2025-10},
}

@inproceedings{meng2011multi,
  title={Multi-score learning for affect recognition: the case of body postures},
  author={Meng, Hongying and Kleinsmith, Andrea and Bianchi-Berthouze, Nadia},
  booktitle={International Conference on Affective Computing and Intelligent Interaction},
  pages={225--234},
  year={2011},
  organization={Springer}
}

@article{sethu2019ambiguous,
  title={The ambiguous world of emotion representation},
  author={Sethu, Vidhyasaharan and Provost, Emily Mower and Epps, Julien and Busso, Carlos and Cummins, Nicholas and Narayanan, Shrikanth},
  journal={arXiv preprint arXiv:1909.00360},
  year={2019}
}

@article{krumhuberRoleFacialMovements2023b,
	title = {The role of facial movements in emotion recognition},
	volume = {2},
	rights = {2023 Springer Nature America, Inc.},
	issn = {2731-0574},
	url = {https://www.nature.com/articles/s44159-023-00172-1},
	doi = {10.1038/s44159-023-00172-1},
	pages = {283--296},
	number = {5},
	journaltitle = {Nature Reviews Psychology},
	shortjournal = {Nat Rev Psychol},
	publisher = {Nature Publishing Group},
	author = {Krumhuber, Eva G. and Skora, Lina I. and Hill, Harold C. H. and Lander, Karen},
	urldate = {2026-12-16},
	date = {2023-05},
	langid = {english},
}

@article{perusquia-hernandezHumanPerceptionBiosignalbased2019,
	title = {Human perception and biosignal-based identification of posed and spontaneous smiles},
	volume = {14},
	rights = {All rights reserved},
	issn = {1932-6203},
	url = {https://dx.plos.org/10.1371/journal.pone.0226328},
	doi = {10.1371/journal.pone.0226328},
	pages = {e0226328},
	number = {12},
	journaltitle = {{PLOS} {ONE}},
	author = {Perusquía-Hernández, Monica and Ayabe-Kanamura, Saho and Suzuki, Kenji},
	editor = {Senju, Atsushi},
	date = {2019-12},
}

@inproceedings{perusquia-hernandezSpatiotemporalFacialMuscle2026,
	title = {Spatiotemporal Facial Muscle Synergy Analysis Reveals Duchenne Marker Alignment in Spontaneous Smiles},
	issn = {2156-8111},
	url = {https://ieeexplore.ieee.org/document/11799205},
	doi = {10.1109/ACII71584.2026.11799205},
	eventtitle = {2026 14th International Conference on Affective Computing and Intelligent Interaction ({ACII})},
	pages = {01--09},
	booktitle = {2026 14th International Conference on Affective Computing and Intelligent Interaction ({ACII})},
	author = {Perusquia–Hernandez, Monica and Dollack, Felix and Tan, Chun Kwang and Namba, Shushi and Ayabe-Kanamura, Saho and Suzuki, Kenji},
	urldate = {2026-12-02},
	date = {2026-09},
	note = {{ISSN}: 2156-8111}
}

@article{albohnSharedSignalHypothesis2022,
	title = {The shared signal hypothesis: Facial and bodily expressions of emotion mutually inform one another},
	volume = {84},
	issn = {1943-393X},
	url = {https://doi.org/10.3758/s13414-022-02548-6},
	doi = {10.3758/s13414-022-02548-6},
	shorttitle = {The shared signal hypothesis},
	pages = {2271--2280},
	number = {7},
	journaltitle = {Attention, Perception, \& Psychophysics},
	shortjournal = {Atten Percept Psychophys},
	author = {Albohn, Daniel N. and Brandenburg, Joseph C. and Kveraga, Kestutis and Adams, Reginald B.},
	urldate = {2026-12-16},
	date = {2022-10-01},
	langid = {english},
}

\begin{samepage}
\section*{Acknowledgements}
This work was supported by the RIEC Nation-Wide Cooperative Research Projects Grant Number R05/A33.

\section*{Author Contributions}
H.L., X.W., M.C., and M.P.-H. conceptualized the study.
H.L., X.W., M.C., F.D., V.S., H.U., K.K., and M.P.-H. contributed to the methodology, visualization, validation, and resources by developing both study protocols and participating in the investigation.
C.-C.C. conducted the pre-experiments on human emotion recognition.
H.L., X.W., M.C., and M.P.-H. collected data from human participants.
H.L. conducted the LLM experiments and performed the formal data analysis.
H.L. developed the software used for stimuli presentation and analysis.
M.C. and F.D. shared supervision of the human study with K.K. and of the LLM study with H.U.
M.P.-H. led and supervised the overall project.
H.L., M.C., M.P.-H., and K.K. aided funding acquisition.
H.L., X.W., M.C., and M.P.-H. wrote the original draft.
All authors critically reviewed and edited the manuscript and approved the final version.

\section*{Competing Interests}
The authors declare no competing interests.

\end{samepage}

\end{document}